\documentclass[10pt,twocolumn,letterpaper]{article}

\usepackage[pagenumbers]{cvpr}    
\definecolor{cvprblue}{rgb}{0.21,0.49,0.74}
\usepackage[pagebackref,breaklinks,colorlinks,allcolors=cvprblue]{hyperref}

\usepackage{graphicx}
\usepackage{booktabs}

\usepackage[accsupp]{axessibility}

\usepackage{makecell}
\usepackage{multirow}
\usepackage{subcaption}

\usepackage[table,xcdraw,dvipsnames]{xcolor}  
\PassOptionsToPackage{dvipsnames, table}{xcolor}

\usepackage[most]{tcolorbox}

\definecolor{ModelGreen}{RGB}{213,232,212}
\definecolor{LightGreen}{RGB}{235, 250, 235}  
\definecolor{MediumLightGreen}{rgb}{0.76, 0.93, 0.76}  
\definecolor{MediumLightBlue}{rgb}{0.75, 0.88, 0.98}   
\definecolor{LightBlue}{rgb}{0.88, 0.95, 1.0}   
\definecolor{LightPink}{rgb}{1.0, 0.92, 0.95}   
\definecolor{MediumLightPink}{rgb}{0.98, 0.80, 0.88} 
\definecolor{LightOrange}{rgb}{1.0, 0.94, 0.84}      
\definecolor{MediumLightOrange}{rgb}{0.98, 0.83, 0.63} 
\definecolor{LightGray}{gray}{0.9}

\definecolor{ComplexColor}{RGB}{244, 159, 10}
\definecolor{SimpleColor}{RGB}{156,236,91}

\definecolor{VividGreenModel}{RGB}{179,255,102}
\definecolor{VividBlueModel}{RGB}{102,178,255}

\usepackage{pifont}
\newcommand{\cmark}{\ding{51}}
\newcommand{\xmark}{\ding{55}}

\newcommand{\ourmethod}{MotionDelta\xspace}
\newcommand{\ourmethodlong}{Motion Differencing Model\xspace}

\definecolor{targetColor}{HTML}{4CD068}

\definecolor{sourceColor}{HTML}{e95958}

\definecolor{diffColor}{HTML}{fee46d}

\definecolor{bpColor}{HTML}{ebebeb}

\usepackage[subtle]{savetrees}

\title{3D Human Motion Differencing}

\author{
Shiyao Xu$^{1}$ \quad Benedetta Liberatori$^{1}$ \quad Nikos Athanasiou$^{3}$ \quad Gül Varol$^{2}$ \quad Paolo Rota$^{1}$ \\
\small{$^{1}$University of Trento \quad $^{2}$LIGM, École des Ponts, IP Paris, Univ Gustave Eiffel, CNRS \quad $^{3}$Max Planck Institute for Intelligent Systems} \\
\tt\small{shiyao.xu@unitn.it}\\
{\tt\small \href{https://xusy2333.com/MotionDelta/}{xusy2333.com/MotionDelta}}
}

\begin{document}
\maketitle
\begin{abstract}
In this paper, we study the task of 3D human motion differencing: given a pair of similar 3D human motions, the objective is to generate a free-form textual description that captures the differences between them.
Motion Differencing has several potential applications, such as generating feedback for motion correction or highlighting stylistic variations.
While recent work has begun to generate corrective instructions from pairs of 3D motions, pairwise motion understanding remains underexplored as a grounded comparison problem. Building on this direction, we focus on grounded comparative understanding, identify the involved body parts, characterize their spatial and temporal differences, and suppress motion content shared by the pair. To this end, we propose \ourmethod, a motion-language model that explicitly captures the fine-grained, body-part-aware, and spatially consistent motion differences through a dedicated difference encoder and explicit body-part supervision. 
Furthermore, we establish a dedicated evaluation benchmark by repurposing the MotionFix dataset originally collected for text-driven motion editing, along with protocols and metrics to systematically evaluate the quality of motion difference description. 
Experiments show that \ourmethod consistently outperforms a variety of baselines over motion-, video-, and language-based methods, especially in difference description and body-part localization, demonstrating a solid step toward explicitly modeling and evaluating structured differences with natural language.
\end{abstract}    
\section{Introduction}
\label{sec:intro}

Large Language Models (LLMs) have recently become a key driver of motion-language methods for 3D human motion.
Beyond improving core capabilities such as motion generation~\cite{lu2025scamo, guo2025motionlab, motionagent} and text-guided editing~\cite{hong2025salad,li2025simmotionedit,motionrefit},  
LLMs have accelerated progress on motion understanding, \ie, mapping complex spatio-temporal body dynamics to language~\cite{motionagent,yazdian2025motionscript}. In this direction, prior work has primarily focused on describing a single motion sequence: short clips in motion captioning
settings~\cite{guo2022tm2t, jiang2023motiongpt, zhou2024avatargpt}, and longer, more structured performances with temporal understanding~\cite{demo, li2025unimotion}. 
We therefore consider a complementary motion understanding setting inspired by how humans refine skills: given two executions of a movement, the model must compare them and verbalize \emph{what changes}.

Describing differences between two 3D human motions is a distinct and practically important problem. In many real-world scenarios, the goal is not merely to caption what a person is doing, but to explain how a performed motion deviates from a reference: which body parts move differently, in what direction, with what timing, and by how much. Such comparative descriptions can enable applications that go beyond offline analysis, including live coaching with actionable feedback (\eg, ``raise the elbows earlier'' or ``reduce torso lean''), as well as controllable animation workflows where motion variations are communicated and edited through language.

\begin{figure}[]
  \centering
  \includegraphics[width=\linewidth]{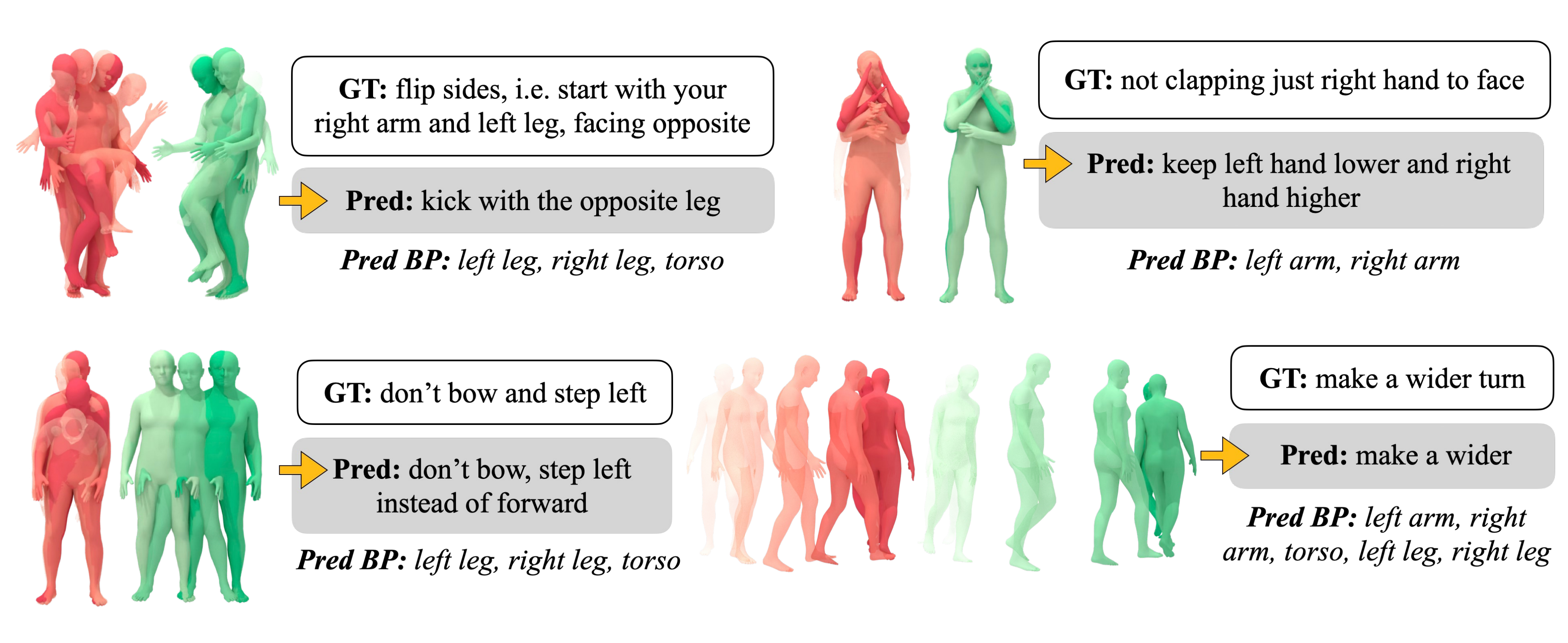}
  \caption{\textbf{3D Human Motion Differencing}. Given a \textcolor{sourceColor}{\textbf{source}} and a \textcolor{targetColor}{\textbf{target}} motion, the task consists of generating the difference caption (Pred) by transforming the source into the target motion and grounding it to the altered body parts (Pred BP). In the visualization, colors gradually darken over time to highlight the temporal progression.
  }
  \label{fig:teaser}
\end{figure}

In the RGB domain, prior works have explored comparative visual understanding at several levels, ranging from conceptual similarity between images~\cite{achille2024interpretable} to differences between procedural steps or human actions in videos~\cite{nagarajan2024step, burgess2025video}, as well as concept-conditioned video similarity~\cite{liberatori2025convisbench}.
These formulations reason about differences between visual observations, which may arise from appearance, objects, scene context, camera viewpoint, or action execution. 
Even for applications targeting actionable feedback, which RGB-based approaches also pursue~\cite{ashutosh2025expertaf}, RGB differencing can still draw on these visual cues to explain a change. 3D motion carries none of that: it is represented in a canonical, root-relative form with no camera viewpoint, and there is no scene context to reason about. A meaningful comparison must instead reason purely about the kinematics: which body parts change, how their poses and trajectories differ in 3D, when the change occurs, and whether it concerns magnitude, duration, tempo, or style.
At the same time, it must separate the intended modification from the motion content shared by the pair, rather than treating the two motions as independent observations.

CigTime~\cite{fang2024cigtime} is the closest prior attempt at this problem: it frames corrective instruction generation as the inverse of motion editing, but relies on synthetically generated instructions and target motions rather than real annotations, restricted to temporally aligned, equal-length source-target pairs. Its evaluation also covers instruction quality and motion reconstruction accuracy, but does not directly assess whether the generated text is grounded in the correct body parts. Building on this direction, we formulate \textbf{3D human motion differencing} as a general pairwise understanding problem, explicitly grounded and evaluated at the body-part level. Given a \emph{source} motion and a \emph{target} motion, the goal is to generate a free-form textual delta describing how the target differs from the source, as illustrated in~\cref{fig:teaser}.
Unlike single motion captioning, this formulation is relational and difference-centric: the description must be defined by the contrast between the two sequences, not in either motion alone. The formulation is also directional, since reversing the source and target generally requires a different description.

MotionFix~\cite{motionfix}, originally collected for text-driven motion editing, has the structure we need, but not the supervision: we augment it with body-part annotations to support grounded differencing.
Each MotionFix sample contains a source motion, a human-annotated editing instruction, and the corresponding target motion. This structure naturally induces a motion pair together with language describing how they differ. 
By leveraging the editing instruction as a \emph{difference caption}, we establish a training and evaluation protocol for grounded motion differencing. Our evaluation assesses not only linguistic quality, but also whether the generated description is correctly grounded in the underlying motion changes, including the body parts involved.

To model these differences, we propose the \ourmethodlong (\ourmethod), which extends a pretrained LLM with 3D human motion as an additional modality.
Motion differencing operates on motion pairs and must identify fine-grained changes across body parts, movement directions, and temporal phases.
A straightforward extension, where two motions are encoded independently and provided to the LLM, fails to explicitly capture these relational and part-level dynamics.
We therefore introduce two complementary mechanisms that make the comparison explicit.
First, a dedicated \emph{difference encoder} couples the source and target motion features through cross-attention and explicit feature residuals, producing difference-aware tokens that represent their source-to-target relationship. Second, an auxiliary \emph{body-part prediction} objective encourages the model to identify the affected body parts alongside the textual description, providing fine-grained supervision for anatomically localized changes.
Together, these components encourage \ourmethod to focus on the motion content that changes, suppress information shared by the pair, and generate descriptions that are more faithfully grounded in the underlying source-to-target transformation.

In summary, our contributions are threefold:
\begin{itemize}
    \item Building on prior corrective instruction generation, we formulate 3D human motion differencing as a directional and difference-centric pairwise understanding problem, with explicit localization of the affected body parts.
    \item We establish a dedicated benchmark for motion differencing by repurposing the MotionFix dataset, composed of real motions samples, and augmenting it with body-part annotations. Our evaluation protocol covers textual quality, semantic retrieval, and body-part localization.
    \item We propose \ourmethod, which explicitly models source-target interactions through a dedicated difference encoder and incorporates auxiliary body-part supervision. On the same MotionFix split, \ourmethod outperforms motion-, video-, and language-based baselines, and competing methods.

\end{itemize}

\section{Related Work}

\subsection{Human Motion Understanding}

Much of prior work in human motion research has focused on the generation side~\cite{tevet2023human,zhang2023generating,petrovich2022temos,chen2023executing}, \ie, synthesizing realistic 3D movements from text or other conditions. More recently, the inverse task of describing motion in natural language has gained increasing attention ~\cite{demo, motionagent,wu2025mgmotionllm,jiang2023motiongpt}. Early motion captioning approaches~\cite{guo2022tm2t,jiang2023motiongpt} adopt discrete motion tokenization via VQ-VAEs and treat captioning as a sequence-to-sequence translation. 
Subsequent work frames motion understanding within unified motion-language models~\cite{zhou2024avatargpt,motionagent,li2025unimotion,wu2025mgmotionllm,tanaka2025unlocking} that jointly handle motion generation and motion captioning, typically by aligning motion tokens with a pretrained LLM through instruction tuning or adapter modules. 
These methods primarily generate a single, global description for an individual motion sequence.

Recent work has moved toward more fine-grained spatial and temporal motion understanding. PoseScript~\cite{delmas2022posescript} maps static 3D poses to language using low-level pose-codes and syntactic templates, while MotionScript~\cite{yazdian2025motionscript} extends this to motion sequences by extracting motion-codes from joint trajectories. MG-MotionLLM~\cite{wu2025mgmotionllm} and UniMotion~\cite{li2025unimotion} support captioning at both sequence and segment levels. FineMotion~\cite{wu2025finemotion} introduces fine-grained body-part and temporal annotations for motion generation and editing. DEMO~\cite{demo} further formulates dense motion captioning, jointly localizing and describing multiple atomic actions within long, compositional motion sequences. Despite their increasing granularity, these approaches reason about individual motions rather than explicitly characterizing the relationship between a pair of motions.

Moving from individual to pairwise understanding, the closest precedents arise from pose and motion correction. FixMyPose~\cite{kim2021agnostic} generates corrective descriptions from pairs of rendered poses, but operates on the 2D images alone. PoseFix~\cite{delmas2024posefix} extends correctional text generation to pairs of static 3D poses, using textual descriptions of how one pose should be modified to match target. 
MotionFix~\cite{motionfix} subsequently extends this to dynamic 3D motion triplets consisting of a source-target similar motion pair, and a human-written edit instruction.  However, MotionFix itself focuses on the forward editing problem, where its TMED model takes the source motion and edit instruction as input and generates the target motion. Follow-up works~\cite{li2025simmotionedit,motionrefit,guo2025motionlab,hong2025salad} further improve text-driven motion editing, but likewise consume text to edit motion rather than producing text from comparisons. 

CigTime~\cite{fang2024cigtime} is the closest prior work to ours. It frames corrective instruction generation from source and target motions as the inverse of motion editing, synthesizes the source-target-instruction triplets with an MDM-based motion editor~\cite{tevet2023human}, and finetunes an LLM over discrete source and target motion tokens. In this design, the relationship between the two motions is inferred implicitly from their token sequences through in-context learning. We share this motion-pair-to-text interface but focus on explicitly representing and grounding the source-to-target differences. In contrast, \ourmethod couples the paired motion representations through cross-attention and feature residuals, while auxiliary body-part supervision encourages the generated description to identify the underlying changes. We establish the motion differencing benchmark based on MotionFix and evaluate not only description quality but also its consistency with altered body parts.

\subsection{Image and Video Difference Captioning}
Close to human motion differencing, there is a line of work that focuses on describing differences in the RGB space.
Image difference captioning generates textual descriptions of the changes between image pairs~\cite{jhamtani-berg-kirkpatrick-2018-learning,hosseinzadeh2021image,kim2021agnostic, imagediff2022,liu2025omnidiff}. 
This paradigm has been extended to the video domain, where the task becomes considerably more challenging due to its continuous temporal dynamics, involving multiple objects, events, and interactions that evolve simultaneously.
StepDiff~\cite{nagarajan2024step} compares procedural steps in instructional videos, while \cite{burgess2025video} identifies fine-grained differences between videos depicting related actions. Other works study more general cross-video comparison, including concept-conditioned video similarity~\cite{liberatori2025convisbench} and benchmarks for multi-video reasoning~\cite{li2025crossvid}.
Closer to human motion applications, ExpertAF~\cite{ashutosh2025expertaf} compares learner performances with expert demonstrations to retrieve actionable commentary and corrective visual guidance. CoachMe~\cite{yeh-etal-2025-coachme} similarly generates coaching instructions from learner and expert videos, with evaluations on boxing and skating. 
These works demonstrate the utility of comparative reasoning for human actions, but often operate on RGB observations, where abundant annotated data is available, and often target application-specific activities. 

In contrast, we tackle the problem from a different perspective by working with 3D human motion, a data-scarce modality, and by targeting general human movements beyond sports. 
This setting requires models that can effectively encode the full spatial-temporal structure of 3D poses while generalizing across a wide variety of motions.

\section{Method}

\begin{figure}[t]
  \centering
  \includegraphics[width=\linewidth]{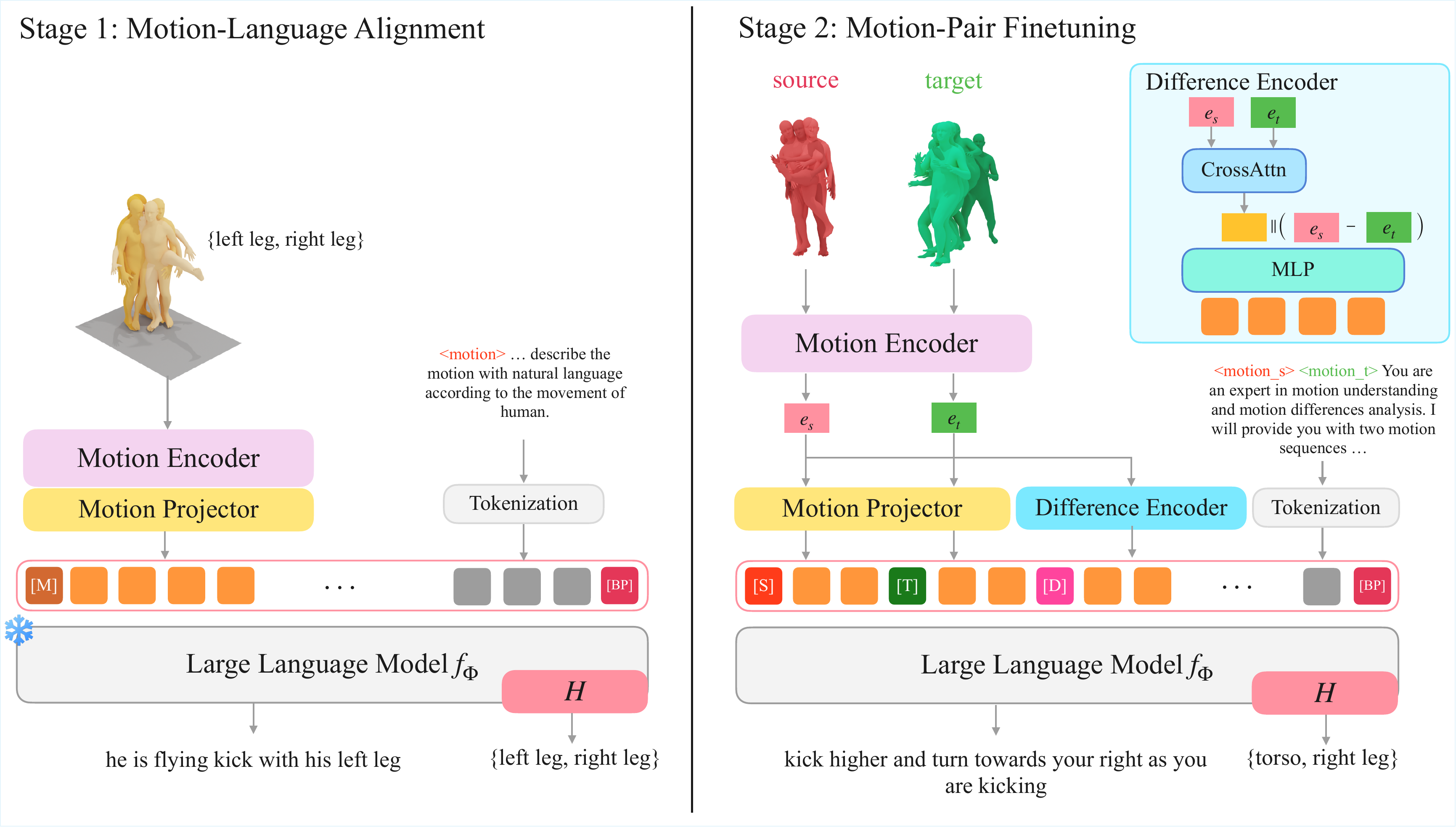}
  \caption{\textbf{Overview of \ourmethod.} We follow a two-stage training strategy.
  In the motion-language alignment stage (left), we train on single motions and keep the $f_\Phi$ frozen while finetuning the remaining components.
  In the motion-pair finetuning stage (right) we train on source-target motion pairs, finetuning also $f_\Phi$ and the introduced difference encoder. }
  \label{fig:pipeline}
\end{figure}

In this section, we first formalize the 3D human motion differencing task (\cref{sec:method_task}).
We then present our dataset construction (\cref{sec:data_const}) followed by 
our proposed method (\cref{sec:method_arch}), and finally describe the training procedure (\cref{sec:method_train}).

\subsection{Problem Formulation}
\label{sec:method_task}
Given a pair of 3D human motion sequences, 3D human motion difference captioning consists in generating a natural language description that characterizes the difference between the two motions.
Formally, let the source and target motions be denoted as $\mathbf{m_s} \in R^{{N_s} \times D}, \mathbf{m_t} \in R^{{N_t} \times D}$, where $N_s$ and $N_t$ are the lengths of the sequences, respectively, and $D$ represents the dimensionality of each pose.
The objective is to learn a mapping $f(\mathbf{m_s},\mathbf{m_t})\rightarrow y$, where $y$ is a free-form motion difference caption describing how the target differs from the source, potentially providing guidance on how the source motion should be modified to reach the target.
Specifically, the textual delta should characterize the spatial or temporal variations, while suppressing content shared by the two sequences.

To explicitly model the spatial grounding, each motion pair is additionally associated with a multi-hot vector $b\in{\{0,1\}}^{K}$ over $K$ predefined body parts, where $b_k=1$ indicates that body part $k$ is involved in the source-to-target transformation. We use this structured label as auxiliary supervision for spatial grounding purposes.

\subsection{Dataset Construction}
\label{sec:data_const}

\begin{table}[]
    \centering
    % \vspace{-.5cm}
    \caption{\textbf{LLM-based body part labeling performance.} We report the per-bodypart accuracy of our LLM-annotated dataset, as well as the simpler baseline calculated on bodypart velocity magnitudes.}
    % \vspace{-.3cm}
    \label{tab:gpt_bp_eval}
    \resizebox{\linewidth}{!}{
    \begin{tabular}{@{}lcccccc@{}}
    \toprule
    Body Part labeling & Left arm & Right arm & Left leg & Right leg & Torso & Mean \\
    \midrule
    Velocity magnitude & 71.11 & 78.02 & \textbf{88.42} & 85.26 & \textbf{84.44} &  81.56 \\
    LLM annotation & \textbf{77.78} & \textbf{86.81} & 86.32 & \textbf{86.32} & 75.56 & \textbf{82.65} \\
    \bottomrule 
    \end{tabular}
    % \vspace{-.8cm}
    }
\end{table}

We adapt the MotionFix~\cite{motionfix} dataset, which is originally collected for text-driven motion editing, to our differencing task. Each data sample consists of a source motion $\mathbf{m_s}$, an editing instruction $y$, and the corresponding target motion $\mathbf{m_t}$. This structure naturally induces a directional motion differencing triplet, where the editing instruction describes the necessary modifications to transform and suppresses the shared contents between the pairs. We retain the official data split and treat the editing instruction as the ground-truth textual delta in our task.

Explicit spatial supervision requires body-part annotations, which existing motion-language datasets do not provide.
To overcome this limitation, we propose an automatic body-part annotation pipeline leveraging the reasoning capabilities of LLMs. Each textual delta $y$ will be mapped to a multi-hot vector $b \in {\{0, 1\}}^K$ indicating the body parts involved in the source-target transformation.
Inspired by prior body-part-aware composition works~\cite{athanasiou23sinc}, we consider $K=5$ body parts: \texttt{\{torso, left arm, right arm, left leg, right leg\}}.

For each MotionFix triplet, we provide the ground-truth editing instruction to the LLM and prompt it to identify the corresponding body-part labels. For example, an instruction such as “raise your \textit{left arm} higher” directly maps to the \textit{left arm}. When the instruction does not explicitly mention a body part (\eg, “do it faster”), the LLM additionally considers the source motion caption as the action prior. Although MotionFix may be temporally trimmed, their corresponding HumanML3D captions still provide useful semantic context about the underlying actions, allowing the LLM to infer which body parts are primarily affected.

We manually verify our LLM-based body-part annotations, following the validation protocol of SINC~\cite{athanasiou23sinc}: 100 randomly selected motion pairs are annotated by hand. For each pair and each body part, the annotator answers ``yes/no/not sure,'' indicating whether the body part is involved, not involved, or ambiguous in the transformation from source to target.  
We then check the accuracy of LLM-based body part labeling by counting only binary agreement and ignoring the optional cases to avoid uncertainty and ambiguity. 
We also consider a kinematic baseline that identifies involved body parts using the source-target velocity differences. However, velocity magnitude measures the kinematic changes alone rather than the semantic involvement. According to \cref{tab:gpt_bp_eval}, the LLM-based annotations achieve higher agreement with human judgments than the velocity-based heuristic, supporting their use as auxiliary supervision.
For more labeling details, please see the supplementary~\cref{sec:supp_data}.

\subsection{\ourmethod: Motion Differencing Method}
\label{sec:method_arch}

Our proposed solution, \ourmethod, is built upon an LLM, denoted as $f_\Phi$. 
To adapt $f_\Phi$ for the human motion differencing task, we augment it with specialized modules for modality alignment and spatial reasoning.
Following prior work~\cite{demo}, we process 3D human motions with a continuous motion encoder $\mathcal{E}_m$, followed by a motion projector $\phi$.

While this approach effectively maps global motion dynamics into the embedding space of $f_\Phi$ and provides an effective solution for single-motion captioning, directly applying it to human motion differencing remains insufficient.
We identify two main challenges in extending it to capturing differences between motions.
The first is that difference captioning requires modeling body-part information, as changes are often spatially localized (\eg, ``stay still and raise \textit{right hand} towards left side''). 
The second is that encoding two motions independently fails to capture their relational dynamics.

To address these challenges, we propose two complementary solutions. 
We augment the model with a body-part prediction head and a dedicated objective, providing fine-grained, part-level guidance, often necessary for describing localized differences. 
In addition, we introduce a dedicated difference encoder to jointly model the relationship between the two motions, capturing differences that are missed when the motions are processed separately.

The overall architecture is trained in a two-stage paradigm, as illustrated in~\cref{fig:pipeline}. In the first stage, we train on \textit{individual} motions, while the second stage focuses on motion \textit{pairs},
i.e., the first stage performs motion captioning to warmup the motion-to-language modality mapping network, and the second stage trains for differencing.
The detailed training procedure is described in Sec.~\ref{sec:method_train}.
The motion encoder $\mathcal{E}_m$, motion projector $\phi$, and body-part head are used throughout, whereas the difference encoder is introduced only in the second stage, as its operation is conditional on the availability of motion-pair inputs.

\noindent\textbf{Body-part Classification.}
To enforce consistent spatial grounding, we incorporate body-part modeling directly into the motion-language representation, equipping $f_\Phi$ with a dedicated body-part prediction head $H$.
Edits and pair transformations usually involve several body parts at once, so we treat the problem as a multi-label problem over $K$ predefined body parts rather than a single-class assignment. 
In the motion-language alignment stage, the labels $y_{\text{bp}}\in\{0,1\}^K$ indicate the body parts that are semantically involved in a single motion. 
In the second stage, each source-target pair $\mathbf{m_s}, \mathbf{m_t}$ is associated with the label $y_\text{bp}$ corresponding to the multi-hot part involved in the difference between the two motions.
Note that we use the supervision of the body part annotations generated with the procedure described in Sec.~\ref{sec:data_const}.
We train the body-part classification head $H$ to predict $y_{\text{bp}}$. 
To do so, we first combine the projected motion embeddings, derived from either a single motion or a motion pair, with the corresponding text embeddings to form a unified input sequence.
We append a learnable \texttt{[BP]} token at the end of this sequence before feeding it into $f_\Phi$. 
As we adopt a decoder-only Transformer architecture, positioning the \texttt{[BP]} token at the end allows it to attend to the entire motion–text context through self-attention, effectively aggregating spatial cues across all inputs.

The hidden state $h_{\texttt{[BP]}}$ corresponding to the \texttt{[BP]} token is then passed through the classification head $H$, which outputs a logit vector over the $K$ predefined body-part classes:
\begin{equation}
    \hat{y}_{\text{bp}} = H(h_{\texttt{[BP]}})\in \mathbb{R}^K.
\end{equation}

\noindent\textbf{Difference Encoder.}
To explicitly capture the differences between a source-target motion pair $(\mathbf{m_s}, \mathbf{m_t})$, we introduce a dedicated difference encoder $\mathcal{E}_d$.
Source and target motions may have different durations, so we first resample both onto a shared temporal grid of length $T=\max(T_s,T_t)$ by linear interpolation.
This makes an index-wise delta well-defined, while we retain the original lengths to encode true elapsed time.

Let $e_s=\mathcal{E}_m(\mathbf{m_s})$ and $e_t=\mathcal{E}_m(\mathbf{m_t})$ denote the resulting motion features.
The difference encoder aligns the target to the source timeline with cross-attention, concatenates this aligned context with the index-wise residual, and compresses the result into a compact set of difference tokens:
\begin{equation}
e_{d}
= \mathcal{E}_d(e_s, e_t)
= \mathrm{MLP}\big(
        \mathrm{CrossAttn}(e_s, e_t)
        \mathbin\Vert
        (e_s - e_t)
    \big),
\end{equation}
where $\mathbin\Vert$ denotes concatenation. 
To align the source and target motions, we also apply 1D temporal RoPE to the queries and keys of attention, using patch-center positions scaled by the original durations $T_s$ and $T_t$.
After interpolation to a common length, two motions with the same number of tokens but different original durations therefore receive different rotary frequencies, so the encoder can distinguish faster from slower executions.
The resulting embedding $e_d$ is injected into $f_\Phi$ along with the individual source and target embeddings, the text embeddings, and the \texttt{[BP]} token, enabling the model to jointly reason over both motion-specific and difference-specific information.

\subsection{Training Strategy}
\label{sec:method_train}

We train the model in two stages. Motion--language alignment serves as a warm-up phase that teaches the model to align motion and language from single-motion inputs and their textual descriptions. Motion-pair finetuning then targets the final task of 3D human motion differencing, where the input is a pair of motions and the output is a comparative description. 
Although the input configuration and activated components differ across stages, both are optimized under a shared training objective, defined as:
\begin{equation}
    \label{eq:loss}
    \mathcal{L} = \mathcal{L}_\text{txt} + \lambda\mathcal{L}_\text{bp},
\end{equation}
where $\mathcal{L}_{\text{txt}}$ is the token-level language generation objective between generated versus ground-truth text, and $\mathcal{L}_{\text{bp}}$ is the binary cross-entropy loss over the $K$ body-parts vectors. The coefficient $\lambda$ balances the language generation objective and the body-part supervision.
We detail the two stages in the following.

\noindent\textbf{Motion-language Alignment.} 
We perform motion-language alignment using unpaired motions, with corresponding ground-truth motion descriptions and body-parts.
Given an input motion $\mathbf{m}$, the model is trained to generate the corresponding caption $y_c$ and body-part associated with the movement $y_{\text{bp}}$. 
During this stage, the LLM $f_\Phi$ is frozen while we adapt the motion encoder, projector and body-part head.

\noindent\textbf{Motion-pair Finetuning.} 
In this stage, given the source-target pair ($\mathbf{m_s}$, $\mathbf{m_t}$), the model is trained to generate the corresponding difference $y_{\text{d}}$ that describes the transformation from the source to the target, and the body-part associated with the difference $y_{\text{bp}}$. 
During this stage, we finetune the LLM $f_\Phi$ with low-rank adaptation (LoRA)~\cite{hu2022lora} while jointly full-finetuning the remaining modules with exception of the LLM tokenizer that remains untouched.

Together, these two stages progressively equip the model with motion--language grounding and comparative, part-aware reasoning required for 3D motion differencing.
\section{Experiments}
\label{sec:exp}

\begin{figure*}[t]
  \centering
  \includegraphics[width=\linewidth]{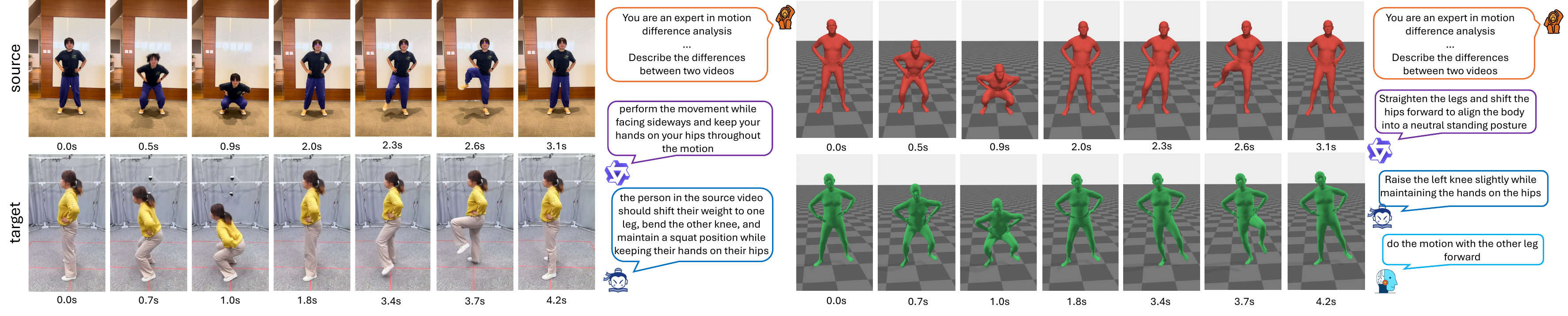}
  \caption{\textbf{Zero-shot motion differencing on an in-the-wild pair.} We compare general-purpose VLMs with \ourmethod on a pair of motions estimated from unconstrained videos. \emph{Left:} operating directly on the original RGB videos. \emph{Right:} rendering the estimated motions from the front viewpoint, removing the visual confounders. Here, \raisebox{-0.5mm}{\includegraphics[height=3.5mm]{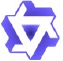}} denotes Qwen3-VL-8B-Instruct~\cite{Qwen3-VL}, \raisebox{-1.0mm}{\includegraphics[height=4.0mm]{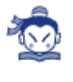}} denotes InternVL-3.5-8B~\cite{wang2025internvl3}, and \raisebox{-1.0mm}{\includegraphics[height=4.0mm]{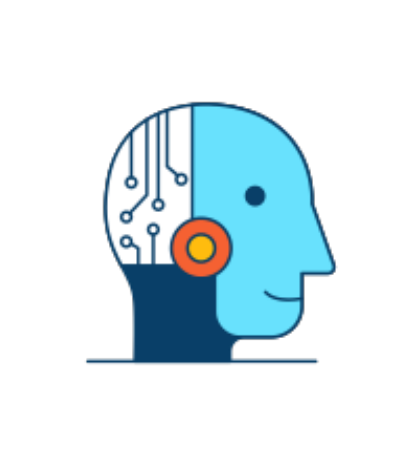}} denotes our \ourmethod.
  } 
  \label{fig:vlms}
  \vspace{-0.3cm}
\end{figure*}

We evaluate \ourmethod on the motion differencing task across three complementary protocols: 
standard captioning metrics, text-to-text retrieval, and body-part grounding. 
We first describe the datasets and metrics (\cref{sec:protocol}), and the implementation details 
(\cref{sec:exp_details}), then compare against baselines from text-only, 
video-language, and motion-language paradigms (\cref{sec:exp:baselines}), and finally ablate the contribution of each 
core component of our architecture (\cref{sec:ablation}).

\subsection{Experimental Protocol}
\label{sec:protocol}
\noindent\textbf{Datasets.}
In the motion-language alignment stage, we train on HumanML3D~\cite{humanml3d}, 
a motion-language dataset sourced from 
AMASS~\cite{AMASS:ICCV:2019} and HumanAct12~\cite{HumanAct12}, containing 11,265 motion sequences. 
We use the provided SMPL pose parameters and apply horizontal left-right flips 
as data augmentation to obtain the STMC motion features~\cite{petrovich24stmc}. 
To provide natural-language supervision, we use motion captions from HumanML3D~\cite{humanml3d}, 
which includes human-annotated textual 
descriptions for motion sequences sourced 
from AMASS and HumanAct12~\cite{HumanAct12}. 
After augmentation, this results in a total of 21,863 motion–text pairs used.
For the motion finetuning stage, we use the MotionFix dataset repurposed for human motion differencing, as detailed in~\cref{sec:data_const}. 
We follow the original split, which provides 5,388/330/1,013 source–target–instruction triplets for train/val/test, respectively. 
We follow the original splits and evaluate on the 1,013 test triplets.
We note that although MotionReFit~\cite{motionrefit} introduces the STANCE dataset, which has a structure similar to MotionFix, the full dataset is not publicly available.

\noindent\textbf{Metrics.}
We evaluate our models on the motion differencing benchmark using three complementary protocols: (i)~Standard Captioning Metrics; (ii)~Text-to-Text Retrieval; (iii)~Body-Part Grounding. Here we detail the metrics for each protocol.

\noindent\textbf{i) Standard Captioning Metrics.} Following video and image captioning standard practices~\cite{chen2015microsoft}, we evaluate the quality of the generated motion difference descriptions using traditional captioning metrics: \textbf{CIDEr}~\cite{vedantam2015cider}, \textbf{BLEURT}~\cite{sellam2020bleurt}, and a \textbf{RoBERTa}-based~\cite{liu2019roberta} semantic similarity. 
CIDEr measures consensus similarity between generated captions and reference captions using TF-IDF-weighted $n$-gram matching.
BLEURT~\cite{sellam2020bleurt} and RoBERTa~\cite{liu2019roberta} similarity further capture the semantic consistency by leveraging pretrained language models. 
Such semantic similarity metrics have been shown to be more reliable than purely n‑gram based measures and better aligned with human judgments of caption quality~\cite{sellam2020bleurt}. 
This is particularly important in our setting: motion differencing descriptions can often be expressed in multiple 
valid ways (\eg, ``start sitting down a bit later'' vs. ``sit down slower''), and strict lexical matching may underestimate semantically correct predictions.

\noindent\textbf{ii) Text-to-Text Retrieval.} 
Similar to \cite{han23_autoad2}, we additionally employ a retrieval-based metric.
Given the generated difference caption, we rank all ground-truth captions in the test set and retrieve the most semantically similar one. 
The similarity between texts is computed using a pretrained sentence encoder; specifically, we use SentenceTransformer (\texttt{all-roberta-large-v1})~\cite{liu2019roberta}.
We measure retrieval performance using Recall@K (\textbf{R@1, R@5, R@20}) and median rank (\textbf{MedR}), where R@K denotes the percentage of times the correct difference caption appears among the top-K retrieved results. 
Higher Recall@K and lower MedR indicate better semantic alignment between generated and reference descriptions.

Following the retrieval evaluation protocols discussed in TMR~\cite{petrovich2023tmr}, the choice of gallery set plays an important role in evaluating text similarity. 
Motion differencing captions often exhibit significant linguistic diversity, and the dataset contains multiple semantically similar descriptions that are not identical to the reference instruction. 
Under the standard protocol, where the entire test set is used as the retrieval gallery, these near-duplicate descriptions may be treated as negatives, which can lead to unfairly penalizing semantically correct predictions. 
To alleviate this issue, we adopt a threshold-based retrieval protocol that relaxes the strict matching requirement, as in~\cite{petrovich2023tmr}. Specifically, ground-truth instructions that are highly similar to the reference instruction are considered acceptable matches during retrieval. We set the similarity threshold to $0.9$ for our final evaluation protocol. 
For completeness, we also report results under the full-gallery protocol without threshold filtering, which serves as a more challenging reference.

\noindent \textbf{iii) Body-Part Grounding.}
We further evaluate whether the generated differencing descriptions correctly localize the altered body-parts. 
To this end, we propose a body-part grounding metric that measures the alignment between the generated textual instructions and the corresponding body-parts. 
We adopt the same LLM-based annotation pipeline described in~\cref{sec:data_const} to annotate the altered body-parts in the predictions. 
We compare these against the ground-truth body-part annotations using multi-label classification metrics, and report the micro F1 score (\textbf{BP F1}).

\subsection{Implementation Details}
\label{sec:exp_details}
% \nikos{made a pass to compact this.}

\noindent\textbf{Motion Representations.} 
We employ the SMPL~\cite{SMPL:2015} body features used in~\cite{petrovich24stmc, li2026frankenmotion}, 
representing each motion as $\mathbf{m} = [r_z, r_{xy}, \alpha, \mathbf{\theta}, \mathbf{J}] \in \mathbb{R}^{N \times 202}$,
where $r_z$ is the pelvis Z-up coordinate, $r_{xy}$ is the pelvis XY linear velocity, 
$\alpha$ is the pelvis yaw angular velocity, $\mathbf{\theta} \in \mathbb{R}^{22 \times 6}$ are the 6D-representation 
SMPL poses, and $\mathbf{J} \in \mathbb{R}^{22 \times 3}$ are local joint positions.
We also report experiments on the 67D MARDM~\cite{MARDM} representation and $22 \times 3$ joints for completeness in the supplement.

\noindent\textbf{Settings.}
We adopt 202-D STMC features and follow 
the sliding-window mechanism of DEMO~\cite{demo} 
(window size 16, stride 8), concatenating learnable positional 
embeddings with motion patches.
We use LLaMA-3.1-8B-Instruct~\cite{llama3} as our language 
model.
The \texttt{[Diff]} token outputs are downsampled to length 8 
to fit the LLM input budget.
Stage~1 trains for 3 epochs ($\text{lr}=5\times10^{-5}$); 
stage~2 trains for 5 epochs with 
LoRA ($r{=}8$, $\alpha{=}256$). We set $\lambda_\text{bp}{=}0.5$ in all experiments.
Training takes $\sim$1 hour on 4$\times$A100 64GB GPUs 
(batch size 8).
Additional details are in the supplement.

\subsection{Comparison with Baselines}
\label{sec:exp:baselines}

To evaluate the effectiveness of our \ourmethod, we compare against representative models across three input paradigms as a set of baselines: \textit{i) } text-only language models that compare semantic motion captions, \textit{ii) } video-language models that reason over rendered motion pairs, and \textit{iii) } motion-language models that directly operate on motion sequences.

\noindent\textbf{i) Text-only Language Models.} We first consider a purely language-based baseline that performs motion differencing using textual descriptions only. Specifically, we retrieve the ground-truth captions corresponding to the source and target motions from HumanML3D~\cite{humanml3d} and fine-tune LLaMA~\cite{llama3} to generate motion difference descriptions based solely on the caption pairs. We refer to this baseline as \textbf{Llama-diff}. Although MotionFix constructs source-target pairs by trimming motions from AMASS~\cite{AMASS:ICCV:2019}, we use the original captions associated with the motions. 
Note that this baseline has access to manually written descriptions, yet these captions are not necessarily fine-grained enough to capture the differences.

\noindent\textbf{ii) Video-Language Models. }Given recent progress in comparative video understanding, a natural question is whether general-purpose VLMs can recover motion differences from rendered 3D sequences.
We therefore select \textbf{Qwen3-VL-8B-Instruct}~\cite{Qwen3-VL} and \textbf{InternVL-3.5-8B}~\cite{wang2025internvl3} as representative baselines. 
As shown in ~\cref{fig:vlms} right, we render source and target in distinct colors, feed the resulting videos into the VLM sequentially, and specify the ranges of source and target frames within the prompt.
To ablate the rendering videos, we also place the source and target motions within the same scene, denoted as \textbf{overlapped} in ~\cref{tab:main_result}, where source and target are superimposed in different colors, similar to the MotionFix visualization style.
Additionally, we input the rendered videos into a recent video action differencing method~\cite{burgess2025video}, using Qwen3-VL as its visual backbone, and obtain comprehensive results denoted as \textbf{VidDiff-Qwen3VL} in ~\cref{tab:main_result}.

\noindent\textbf{iii) Motion-Language Models.} Finally, we compare with models that operate directly on structured 3D motion. As the closest prior work, we train \textbf{CigTime~\cite{fang2024cigtime}} on the same MotionFix training split, and evaluate it under our protocol. 
We also adapt \textbf{DEMO}~\cite{demo}, originally developed for dense motion captioning, to accept paired motions, and evaluate both zero-shot (\textbf{DEMO-zs}) and fine-tuned variants within the same MotionFix supervision as ours.
These provide modality-matched baselines while leaving the pairwise relationship to be learned implicitly, without the dedicated difference representation or body-part supervision introduced by \ourmethod.

As shown in~\cref{tab:main_result}, our proposed \ourmethod consistently matches or outperforms all baseline models.
Among the baselines, Llama-diff achieves competitive grounding performance (BP F1), but performs poorly on captioning metrics, highlighting the limitation of relying solely on textual descriptions. 
VLM baselines show moderate improvements in captioning and retrieval metrics, but remain limited in body-part grounding, likely due to the domain gap between rendered motion videos and real video pretraining data. 
Fine-tuned DEMO and CigTime, operating directly on structured 3D motions, improve captioning scores relative to Llama-diff and video-language models but remain limited in retrieval and grounding metrics. 

In contrast, \ourmethod achieves substantial gains across all metrics: it significantly improves captioning quality (CIDEr $+13.87$ vs. the best baseline), boosts retrieval accuracy (R@1 nearly doubled compared to DEMO), and achieves the highest body-part grounding F1 score ($87.29$\%), demonstrating its ability to generate accurate, spatially grounded descriptions of motion differences. 
These results validate the effectiveness of our approach in jointly modeling motion features, differences, and body-part-level spatial information.

To further assess robustness under a more challenging setup, we report retrieval results using the full-gallery protocol, where all test captions are considered potential matches without threshold-based filtering, as described in~\cref{sec:protocol}.
We report results in the supplementary~\cref{tab:t2t}. 
As expected, performance generally decreases under this stricter evaluation.
Nonetheless, \ourmethod still maintains a clear advantage over all baselines.

Finally, we perform an analysis on the body-part grounding. 
We partition the full test set based on the altered body parts. 
We consider four macro groups: (1) \texttt{upper-body}, (2) \texttt{lower-body}, (3) \texttt{whole-body}, and (4) \texttt{transition}, which typically correspond to locomotion-like changes that are harder to localize to specific body parts. 
We report BP F1 results of our \ourmethod and baselines grouped by these subsets in the supplementary~\cref{tab:bp}.
As expected, whole-body motions prove to be the most challenging across all methods, while upper-body motions are generally the easiest to ground.
\ourmethod consistently achieves the highest or the second-highest BP F1 scores across all subsets, demonstrating its robust grounding performance regardless of motion type.

\begin{figure}[]
    \centering
    \includegraphics[width=\linewidth]{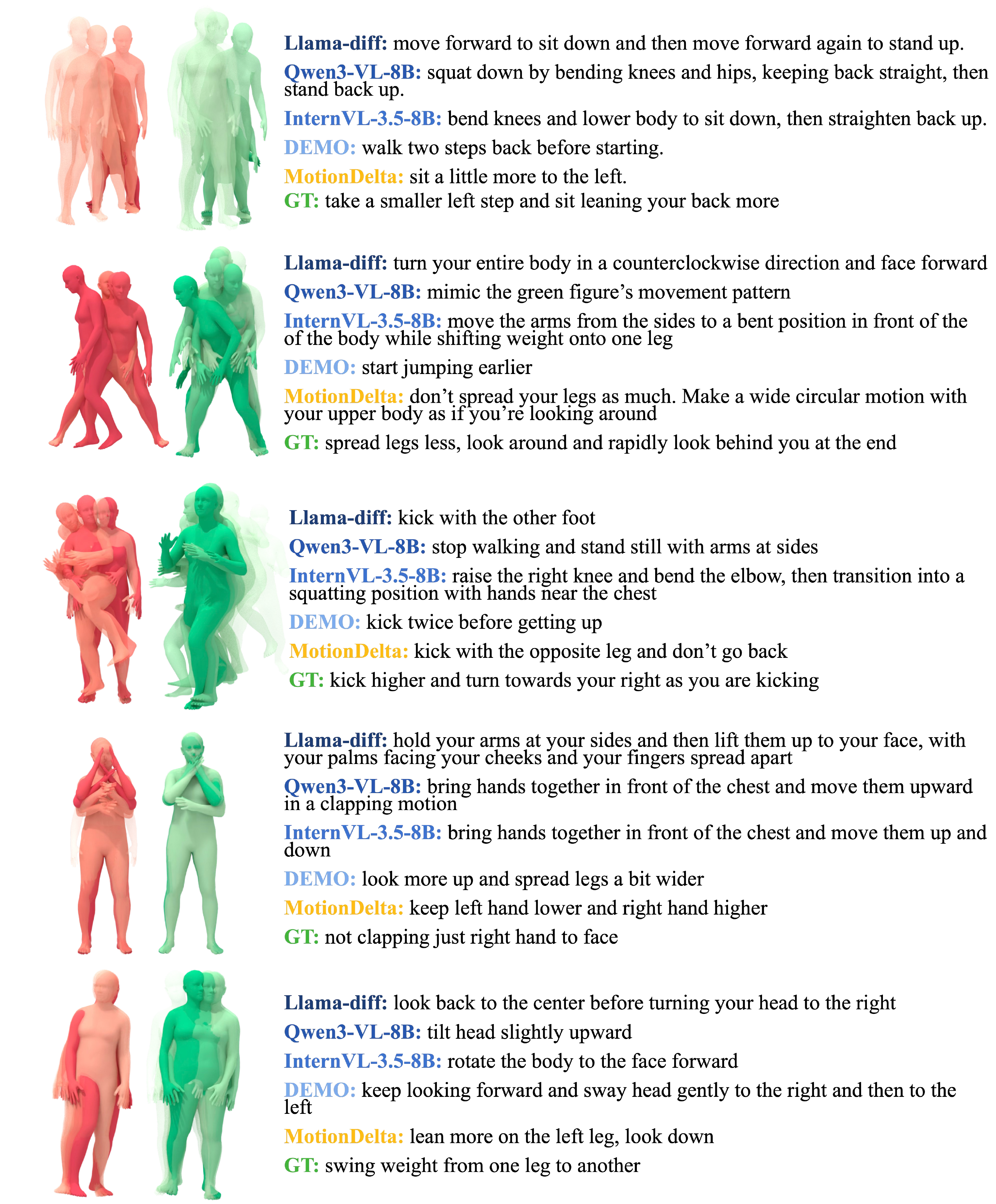}
    \caption{Results on \textbf{3D human motion differencing} benchmarks. We compare our \ourmethod with variations of models, including text-only language model, Llama-diff~\cite{llama3}; video-language models, Qwen3-VL-8B-Instruct~\cite{Qwen3-VL} and InternVL-3.5-8B~\cite{wang2025internvl3}; and motion-language model, DEMO~\cite{demo}. \ourmethod can perform well on both spatial-aware differencing (``lean more on left leg''), and overall general differencing (``make a wider circular'').}
    \label{fig:main_result}
    % \vspace{-.5cm}
\end{figure}

\cref{fig:main_result} further presents qualitative comparisons between \ourmethod and all baselines. 
For each example, we show the source motion, the target motion, the predicted difference captions, and the corresponding ground-truth descriptions. 
Overall, \ourmethod produces captions that more accurately capture the differences between the motion pairs and align more closely with the ground-truth annotations.
We further provide an in-the-wild zero-shot diagnostic in~\cref{fig:vlms}. General-purpose VLMs are sensitive to viewpoint, appearance, and occlusion in the original videos, as we discussed in~\cref{sec:intro}, and continue to misidentify the involved body parts even given the rendered canonical videos. In contrast, \ourmethod directly identifies the intended \emph{opposite-leg} and transformation without additional adaptation.

\begin{table*}[t]
    \centering
    \caption{\textbf{Main results for 3D human motion differencing on MotionFix~\cite{motionfix}.} We compare our proposed \ourmethod against baselines introduced in \cref{sec:exp:baselines}: \textit{\textbf{(i)} text-only language models}, Llama-diff, using human-written motion captions (T), \textit{\textbf{(ii)} video-language models}, QwenVL, InternVL, and VidDiff with QwenVL as backbone, using rendered videos (V), and \textit{\textbf{(iii)} motion-language models}, DEMO, CigTime, and \ourmethod, operating directly on structured 3D motions (M). \textit{ZS} denotes zero-shot evaluation, while \textit{overlapped} denotes superimposing the source and target motions in the same rendering frames.}

    \label{tab:main_result}
    \vspace{-.3cm}
    \resizebox{\linewidth}{!}{
    \begin{tabular}{@{}lc|ccc|cccc|c@{}}
    \toprule
    & & \multicolumn{3}{c|}{Captioning} 
    & \multicolumn{4}{c|}{T2T Retrieval $\tau=0.9$} & \multicolumn{1}{c}{Grounding}  \\
    Method  & Input & CIDEr $\uparrow$ & BLEURT $\uparrow$& RoBERTa $\uparrow$& R@1 $\uparrow$ & R@5 $\uparrow$ & R@20 $\uparrow$ & MedR $\downarrow$ & BP F1 $\uparrow$ \\
    \midrule
    Llama-diff~\cite{llama3} & T & 10.72 & 30.24 & 50.85 & 4.94 & 13.62 & 25.67 & 131.0 & \underline{74.81} \\
    \midrule
    Qwen3-VL-8B~\cite{Qwen3-VL} (ZS) & V & 14.36 & 29.35 & \underline{53.75} & 3.65 & 9.48 & 22.70 & 211.0 & 72.94 \\
    
    Qwen3-VL-8B~\cite{Qwen3-VL} (ZS) overlapped & V & 9.30 & \underline{31.95} & 51.71 & 4.64 & 12.04 & 21.03 & 267.0 & 74.23 \\
    
    InternVL-3.5-8B~\cite{wang2025internvl3} (ZS) & V & 11.33 & \textbf{32.53} & \underline{53.75} & 4.34 & 11.94 & 20.43 & 253.0 & 72.22   \\

    VidDiff~\cite{burgess2025video}-Qwen3VL & V & 18.82 & 28.44 & 53.15 & \underline{6.52} & \underline{14.81} & \underline{29.91} & \underline{94.0} & 74.27 \\

    \midrule
    DEMO~\cite{demo}(ZS) & M & 5.61 & 17.78 & 29.85 & 0.10 & 1.58 & 6.71 & 324.0 & 52.50  \\
    
    DEMO~\cite{demo} & M & 20.04 & 25.40 & 49.52  & 3.85 & 9.08 & 19.05 & 180.5 & 72.78 \\
    
    CigTime~\cite{fang2024cigtime} & M & \underline{22.86} & 26.12 & 47.33 & 1.88 & 5.92 & 15.0  & 244.0 & 62.86\\

    \rowcolor{gray!20}\textbf{\ourmethod(Ours)} & M & \textbf{36.73} & 30.96 & \textbf{56.50}  & \textbf{7.90} & \textbf{16.88} & \textbf{32.48} & \textbf{72.0} & \textbf{87.29}  \\
    \bottomrule 
    \end{tabular}
    }
    \vspace{-0.3cm}
\end{table*}

\subsection{Ablation Study} 
\label{sec:ablation}

\begin{table}[t]
    \centering
    \caption{Ablation Studies on the MotionFix dataset.}
    \label{tab:ablation}
    \resizebox{\linewidth}{!}{
    \begin{tabular}{@{}cc|ccc|cccc|c@{}}
    \toprule
    \multicolumn{2}{c|}{Component} 
    & \multicolumn{3}{c|}{Captioning} 
    & \multicolumn{4}{c|}{T2T Retrieval $\tau=0.9$} & \multicolumn{1}{c}{Grounding}  \\
    BP & $\mathcal{E}_d$ & CIDEr $\uparrow$ & BLEURT $\uparrow$& RoBERTa $\uparrow$& R@1 $\uparrow$ & R@5 $\uparrow$ & R@20 $\uparrow$ & MedR $\downarrow$ & BP F1 $\uparrow$ \\
    \midrule
    \xmark & \xmark & 27.29 & 25.20 & 50.28 & 5.13  & \underline{16.39} & 23.20 & 111.0 & 74.12 \\
    \xmark & \cmark & \underline{29.06} & 27.17 & 52.13 & \underline{5.82} & 15.79 & 28.43 & \underline{99.0} & 74.63 \\
    \cmark & \xmark & 29.00 & \underline{28.87} & \underline{55.20} & 5.03 & 15.60 & \underline{29.02} & 109.0 & \textbf{89.32}\\
    \cmark & \cmark & \textbf{36.73} & \textbf{30.96} & \textbf{56.50} & \textbf{7.90} & \textbf{16.88} & \textbf{32.48} & \textbf{72.0} & \underline{87.29} \\
    \bottomrule
    \end{tabular}
    \vspace{-0.3cm}
    }
\end{table}

In this section, we ablate the contribution of the two main components in \ourmethod: the body-part classification head and the difference encoder. 

\noindent\textbf{Body-part classification} 
In this experiment, we remove the \texttt{[BP]} token and the dedicated body-part head $H$, resulting in a model that does not receive explicit body-part supervision. 
The training objective reduces to the standard cross-entropy loss $\mathcal{L}_\text{txt}$ of the language model. 
As shown in ~\cref{tab:ablation} (Row 2), removing body-part supervision leads to a substantial degradation in motion differencing performance across all metrics and particularly on the body-part grounding evaluation. 
Incorporating body-part supervision yields an improvement of $+12.7\%$ in BP F1, indicating that jointly training with body-part supervision results in difference captions that more precisely match the localized changes present in the ground truth motion.

\noindent\textbf{Difference Encoding} 
In this experiment we remove the Difference Encoder $\mathcal{E}_d$ from the second training stage. 
Instead, the LLM model receives the source and target motions independently and must implicitly infer their differences.
As we show in ~\cref{tab:ablation} (Row 3), removing this component leads to a noticeable drop in captioning performance. 
Interestingly, the body-part grounding performance shows a slight improvement. 
We attribute this effect to the simplified architecture and the strong supervision provided by the body-part prediction objective.

Consistently, removing both modules (Row 1) leads to an even larger performance degradation, further confirming the benefit of combining the two.

\section{Conclusion}
We presented a grounded formulation of 3D human motion differencing, which takes a pair of motions as input and generates a natural-language description of how the target deviates from the source, enabling fine-grained and actionable feedback for applications such as coaching and motion editing.
To support this setting, we built a benchmark on top of the MotionFix dataset, with an evaluation protocol spanning both caption quality and body-part grounding, and we provided a diverse set of baselines for systematic comparison.
We also proposed \ourmethod as a dedicated solution to this problem, combining a difference-aware representation with explicit body-part supervision to better capture localized changes, and demonstrated strong performance across quantitative and qualitative evaluations.
A current limitation is that our study is constrained to relatively short motion clips, largely due to the availability of annotated 3D motion data; addressing this limitation calls for larger-scale datasets with longer sequences and richer annotations, which would extend 3D human motion differencing to long-horizon, multi-stage activities.

% \clearpage
\section*{Acknowledgments} The authors acknowledge the ANR project CorVis ANR-21-CE23-0003-01 CorVis. The authors thank the Deep Learning Lab of the ProM Facility for the GPU time. This work is also supported by the EU Horizon project ELLIOT (No. 10121439).

{
    \small
    \bibliographystyle{ieeenat_fullname}
    \bibliography{main}
}

\clearpage

% \clearpage
\appendix
\setcounter{page}{1}
{\noindent \large \bf {APPENDIX}}\\
\renewcommand{\thefigure}{A.\arabic{figure}} % \thesection instead of A would make it A.1, B.1...
\setcounter{figure}{0} 
\renewcommand{\thetable}{A.\arabic{table}}
\setcounter{table}{0} 
\renewcommand{\thesection}{A.\arabic{section}}

This Appendix consists of three parts: ~\cref{sec:supp_exp} supplements the experimental results, including results on the STANCE dataset~\cite{motionrefit}, explanation, and the metric analysis across different body parts; ~\cref{sec:supp_method} provides further details about the method, including the prompt details used in training and module details, and details of the human verification of our LLM-based bodypart annotation; ~\cref{sec:supp_failure} finally summarize some failure case of the method.
The Appendix also provides qualitative results in video format, easily accessible by opening the file \textcolor{red}{index.html} in a web browser. The file is located within the provided zipped folder. These videos provide dynamic results presented in the paper.

\section{Additional Experimental Results}
\label{sec:supp_exp}

\subsection{Results on STANCE}

To further demonstrate the robustness of our proposed method \ourmethod, we report results on the STANCE dataset~\cite{motionrefit}.
Similar to MotionFix~\cite{motionfix}, STANCE is a text-driven 3D human motion editing dataset, composed of 
source motions paired with target motions and corresponding editing instructions.
It supports multiple editing tasks such as body-part replacement, motion style transfer, and fine-grained motion adjustment. 

As the full dataset has not yet been fully open-sourced, we conduct our experiments using the released samples.
While a marginal number of style transfer samples (approximately 300) are available, we focus on the fine-grained motion adjustment task, which constitutes the primary released portion of the data.
Following the partition provided by the authors for this subset, we utilize 3,881 samples for training, 137 for validation, and 393 for testing.
We repurpose this subset for the 3D human motion differencing task, adhering to the same procedure detailed in Sec. 3.2.

\begin{figure*}[]
    \centering
    \includegraphics[width=\linewidth]{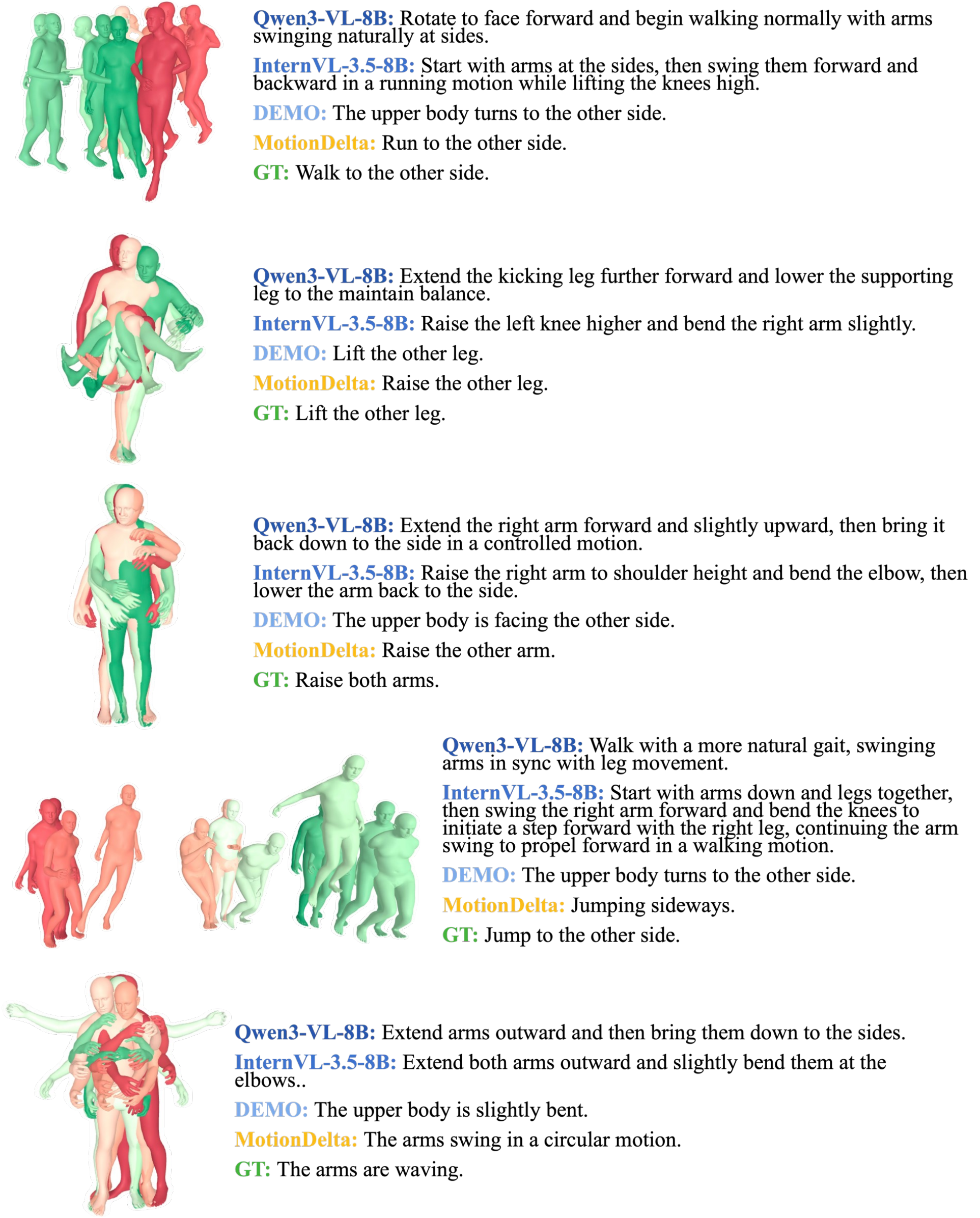}
    \caption{3D human motion differencing results on STANCE~\cite{motionrefit}. We compare our \ourmethod with variations of models, including video-language models, Qwen3-VL-8B-Instruct~\cite{Qwen3-VL} and InternVL-3.5-8B~\cite{wang2025internvl3}; and motion-language model, DEMO~\cite{demo}. \ourmethod can perform well on both spatial-aware differencing (``Raise the other leg''), and overall general differencing (``Jumping sideways'').}
    \label{fig:supp_stance}
\end{figure*}

We present the results in~\cref{fig:supp_stance} and~\cref{tab:supp_stance}.
Note that we do not include the Llama-diff baseline introduced in Sec. 4.3 as STANCE does not provide ground truth annotations for individual source and target motions in the motion-adjustment category data. 
As shown in~\cref{fig:supp_stance}, the ground truth edits in STANCE are generally short and concise, e.g., ``Lift the other leg''. By contrast, the video-based baselines tend to produce more verbose descriptions, which are less aligned with the target caption style and therefore perform poorly on captioning metrics, particularly CIDEr, which is more sensitive to n-gram overlap and keyword matching. Overall, our \ourmethod consistently outperforms the competing methods, generating outputs that more closely match the ground truth in both semantics and distribution.

\begin{table*}[]
    \centering
    \caption{\textbf{Main results on 3D human motion differencing on STANCE~\cite{motionrefit}.} We compare our proposed \ourmethod against our baselines introduced in Sec. 4.3. Note that Qwen and InternVL are used as zero-shot (ZS) VLMs on rendered videos (V). DEMO and \ourmethod ingest 3D motions (M).}
    \label{tab:supp_stance}
    \vspace{-.3cm}
    \resizebox{\linewidth}{!}{
    \begin{tabular}{@{}lc|ccc|cccc|c@{}}
    \toprule
    & & \multicolumn{3}{c|}{Captioning} 
    & \multicolumn{4}{c|}{T2T Retrieval $\tau=0.9$} & \multicolumn{1}{c}{Grounding}  \\
    Method  & Input & CIDEr $\uparrow$ & BLEURT $\uparrow$& RoBERTa $\uparrow$& R@1 $\uparrow$ & R@5 $\uparrow$ & R@20 $\uparrow$ & MedR $\downarrow$ & BP F1 $\uparrow$ \\
    \midrule
    Qwen3-VL-8B~\cite{Qwen3-VL} (ZS) & V & 7.42 & 34.45 & 49.25 & \underline{8.14} & 15.78 & 26.97 & \textbf{56.0} & \underline{76.77} \\
    InternVL-3.5-8B~\cite{wang2025internvl3} (ZS) & V & 7.83 & 37.35 & 51.15 & \textbf{10.18} & \underline{16.79} & 29.52 & 62.0 & 68.78 \\
    DEMO~\cite{demo} & M & \underline{133.12} & \textbf{50.53} & \underline{60.82} & 4.58 & 12.72 & \underline{30.79} & \underline{77.0} & 76.17\\
    \rowcolor{gray!20}\textbf{\ourmethod(Ours)} & M & \textbf{152.88} & \underline{49.64} & \textbf{62.23} & 4.33 & \textbf{26.97} & \textbf{35.37} & \textbf{56.0} & \textbf{90.34} \\
    \bottomrule 
    \end{tabular}
    }
\end{table*}

\subsection{Different Motion Representations}

In ~\cref{tab:supp_repret}, we report results using alternative motion representations: 3D joints and MARDM-67~\cite{MARDM}. 
This ensures a fair evaluation with existing baselines using 3D joins, such as DEMO~\cite{demo}.
While the choice of motion representation does influence the absolute performance, the comparison with baseline consistently demonstrates the effectiveness of our method.

\begin{table*}[t]
    \centering
    \caption{\textbf{Ablations on motion representations.} We train \ourmethod with different motion representations on the MotionFix~\cite{motionfix} dataset.
    }
    \vspace{-.3cm}
    \label{tab:supp_repret}
    \resizebox{\linewidth}{!}{
    \begin{tabular}{@{}l|ccc|cccc|c@{}}
    \toprule
    & \multicolumn{3}{c|}{Captioning} 
    & \multicolumn{4}{c|}{T2T Retrieval $\tau=0.9$} & \multicolumn{1}{c}{Grounding}  \\
    Representations & CIDEr $\uparrow$ & BLEURT $\uparrow$& RoBERTa $\uparrow$& R@1 $\uparrow$ & R@5 $\uparrow$ & R@20 $\uparrow$ & MedR $\downarrow$ & BP F1 $\uparrow$ \\
    \midrule
    joints & 28.36 & 29.33 & 54.46 & 5.13 & 15.6 & 28.13 & 119.0 & \textbf{87.98} \\
    MARDM~\cite{MARDM} & \underline{34.20} & \underline{30.71} & \textbf{56.52} & \underline{7.60} & \underline{15.89} & \underline{29.81} & \underline{86.0} & \underline{87.87} \\
    STMC~\cite{petrovich24stmc} & \textbf{36.73} & \textbf{30.96} & \underline{56.50} & \textbf{7.90} & \textbf{16.88} & \textbf{32.48} & \textbf{72.0} & 87.29\\
    \bottomrule 
    \end{tabular}
    }
\end{table*}

\subsection{Analysis for Body-Part Distribution}
\label{sec:supp_bp_analysis}

\begin{figure}[]
    \centering
    \begin{subfigure}{0.48\linewidth}
        \centering
        \includegraphics[width=\linewidth]{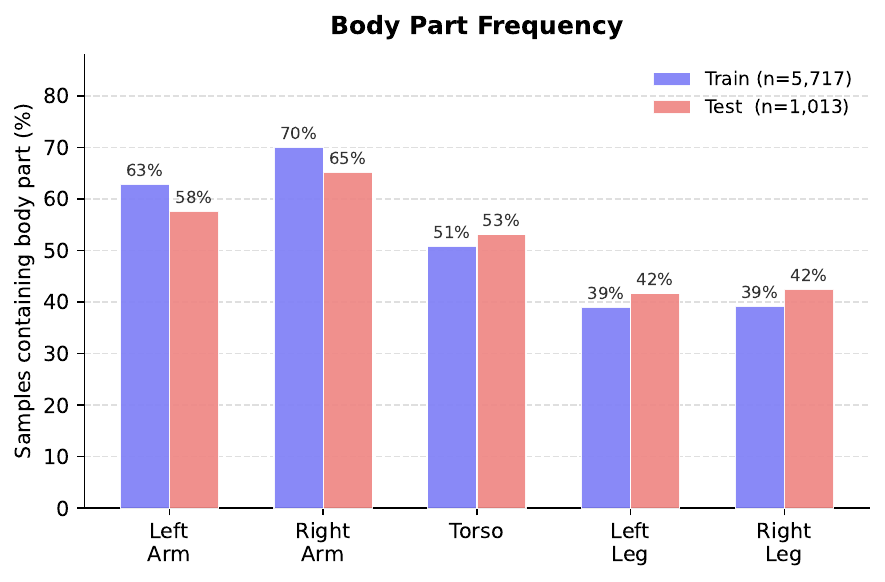}
        \caption{Body-part distribution.}
        \label{fig:bp_distribution}
    \end{subfigure}
    \hfill
    \begin{subfigure}{0.48\linewidth}
        \centering
        \includegraphics[width=\linewidth]{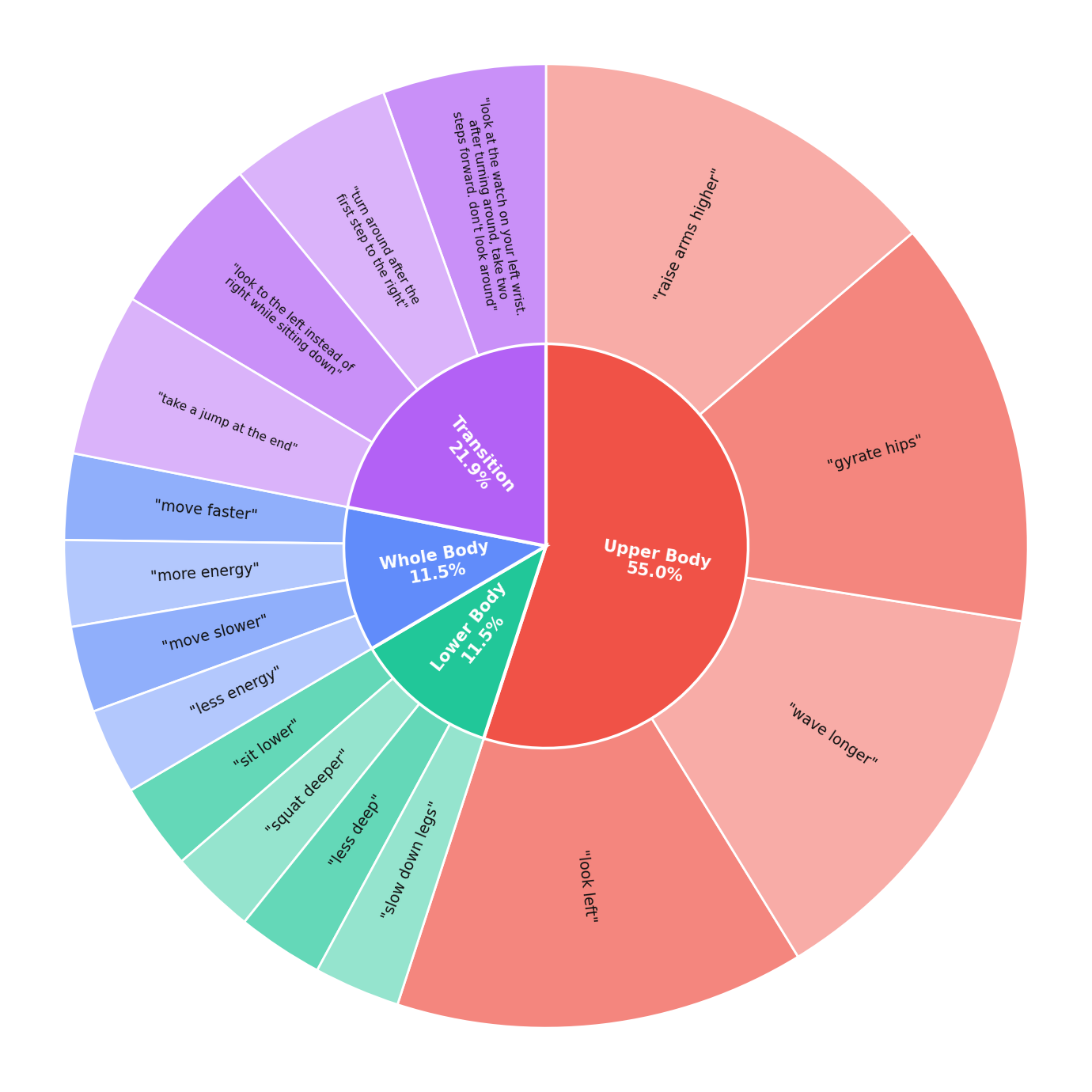}
        \caption{Category distribution on test set.}
        \label{fig:bp_category}
    \end{subfigure}
    
    \caption{Analysis of the MotionFix dataset: (a) shows the overall distribution of annotated body parts, while (b) breaks down the categories specifically for the test set.}
    \vspace{-.5cm}
    \label{fig:supp_bp}
\end{figure}

As a supplement to the body-part annotation process described in Sec. 3.2, we further examine the distribution of body parts in the dataset in~\cref{fig:supp_bp}(a) and provide a detailed analysis of model performance across different body parts, as shown in~\cref{tab:supp_bp_analysis}. This offers a more comprehensive assessment of the influence of body-part variations.

For the dataset used in the motion-language alignment stage, we perform body-part annotation using the following prompt:

\begin{tcolorbox}[breakable, enhanced jigsaw, title=Body Part Annotation Prompt on HumanML3D]
You are an expert in motion understanding and analysis. The following is the annotation of a person performing some actions.
Identify the involved body parts during this process out of \textcolor{blue}{\{left arm, right arm, left leg, right leg, torso\}}.

Here are some examples:

'raise your left hand higher and wave wider in the end' $\to$ 'left arm'

'Wave your right hand faster' $\to$ 'right arm'

Directly return the body parts involved without extra explanation or bullets.

\label{tab:prompt_bp_h3d}
\end{tcolorbox}

Given the source-target-instruction triplets, we annotate the involved body parts with the following prompt:

\begin{tcolorbox}[breakable, enhanced jigsaw, title=Body Part Annotation Prompt on MotionFix]
You are an expert in motion understanding. I will provide a description of a source motion and an instruction to modify it.
Your task is to identify the body parts involved in the modification, chosen from \textcolor{blue}{{\{left arm, right arm, left leg, right leg, torso\}}}.
Specific Guidelines:

1. If the instruction explicitly mentions a body part (e.g., 'raise left hand'), include it.

2. If the instruction is general (e.g., 'slower', 'faster', 'reverse'), identifying which body parts are performing the primary action in the Source Motion and attribute the change to them. Do NOT default to 'whole body' unless the motion actually involves the whole body (like walking, jumping).

3. Return the body parts, comma-separated.

Source Motion: \textcolor{red}{\{{source\_motion}\}}
Instruction: \textcolor{green!80!black}{\{{instruction}\}}

Involved Body Parts:
\label{tab:prompt_bp}
\end{tcolorbox}

Specifically, we analyze the distribution of body parts after annotation in~\cref{fig:supp_bp}(a). The results clearly show that MotionFix is an arm-dominant dataset, with arm-related changes appearing in nearly 2/3 of the samples.
Moreover, the data is heavily skewed towards upper-body, or arm-centric, edits; almost 50\% of samples involve arms but no legs. Based on this observation, we further divided the data into 4 categories: \texttt{upper body, lower body, whole body, transition} according to the bp annotation, in combination with the instruction text. 

\begin{itemize}
    \item upper body: change involves arms/hands/head/neck (no legs in bp annotations)
    \item lower body: change involves legs/feet/knees (no arms in bp annotations)
    \item whole body: change involves BOTH upper and lower body (arms + legs in bp annotations)
    \item transition: change is a locomotion/spatial action (walk, jump, sit, turn around, etc.) mainly detected from instruction text.
\end{itemize}

The resulting category destruction is shown in~\cref{fig:supp_bp}(b), and we further report the evaluation metrics for each category in~\cref{tab:supp_bp_analysis}.
The results indicate that whole-body motion changes are more challenging to describe, which is consistent with intuition, as they involve a larger number of body parts and more complex coordination.
In addition, upper-body edits are often more subtle and occur in more closely related source-target triplets, making the corresponding differences harder to capture.

\begin{table*}[]
    \centering
    \vspace{-.5cm}
    \caption{Per body-part category analysis.}
    \vspace{-.3cm}
    \label{tab:supp_bp_analysis}
    \resizebox{\linewidth}{!}{
    \begin{tabular}{@{}l|ccc|cccc|c@{}}
    \toprule
    & \multicolumn{3}{c|}{Captioning} 
    & \multicolumn{4}{c|}{T2T Retrieval $\tau=0.9$} & \multicolumn{1}{c}{Grounding}  \\
    BP Group & CIDEr $\uparrow$ & BLEURT $\uparrow$& RoBERTa $\uparrow$& R@1 $\uparrow$ & R@5 $\uparrow$ & R@20 $\uparrow$ & MedR $\downarrow$ & BP F1 $\uparrow$ \\
    \midrule
    upper(\#557) & 32.36 & \underline{31.49} & \textbf{59.25} & \textbf{9.16} & 20.29 & 37.70 & 48.0 & \textbf{90.41}\\
    lower(\#117) & \underline{42.87} & 29.20 & 55.24 & 7.69 & \textbf{27.35} & \textbf{52.14} & \textbf{18.0} & 86.67 \\
    whole(\#117) & 17.14 & 25.15 & 45.46 & 8.55 & 19.66 & 35.04 & 37.0 & 83.03 \\
    transition(\#222) & \textbf{43.14} & \textbf{33.62} & \underline{56.08} & \underline{8.56} & \underline{22.52} & \underline{43.69} & \underline{28.0} & \underline{87.63} \\
    \bottomrule 
    \end{tabular}
    \vspace{-.5cm}
    }
\end{table*}

\begin{table}[t]
\centering
\label{tab:bp_t2t}
\begin{minipage}[t]{0.49\linewidth}
\centering
\caption{T2T retrieval evaluation on MotionFix~\cite{motionfix} when using the full test set gallery.}
\label{tab:t2t}
% \vspace{-.3cm}
\resizebox{\linewidth}{!}{
\begin{tabular}{@{}l|cccc@{}}
\toprule
\multirow{2}{*}{Method} 
& \multicolumn{4}{c}{T2T Retrieval normal} \\
& R@1 $\uparrow$ & R@5 $\uparrow$ & R@20 $\uparrow$ & MedR $\downarrow$ \\
\midrule
Llama-diff~\cite{llama3} & \underline{1.48} & \underline{5.92} & \underline{12.83} & \underline{262.0} \\
Qwen3-VL-8B~\cite{Qwen3-VL} & 0.69 & 2.07 & 7.40 & 306.0 \\
InternV-3.5-8B~\cite{wang2025internvl3} & 0.69 & 1.78 & 6.22 & 352.0 \\
DEMO~\cite{demo} & 0.89 & 3.16 & 9.18 & 312.0 \\
\rowcolor{gray!20}\textbf{\ourmethod} & \textbf{1.97} & \textbf{6.91} & \textbf{17.57} & \textbf{152.0} \\
\bottomrule
\end{tabular}}

\end{minipage}
\hfill
\begin{minipage}[t]{0.49\linewidth}
\centering
\caption{BP grounding evaluation on MotionFx~\cite{motionfix} divided by macro groups.}
\label{tab:bp}
% \vspace{-.3cm}
\resizebox{\linewidth}{!}{
\begin{tabular}{@{}l|cccc@{}}
\toprule
\multirow{3}{*}{Method} 
& \multicolumn{4}{c}{BP F1 $\uparrow$} \\
& upper & lower & whole  & transition \\
& \#557 & \#117 & \#117 & \#222 \\ 
\midrule
Llama-diff~\cite{llama3} & 74.74 & 61.56 & \textbf{83.21} & 74.95 \\
Qwen3-VL-8B~\cite{Qwen3-VL} & \underline{75.25} & 57.97 & 79.48 & 72.10 \\
InternVL-3.5-8B~\cite{wang2025internvl3} & 72.81 & 60.33 & 80.13 & 71.65 \\
DEMO~\cite{demo} & 70.88 & \underline{62.14} & 80.13 & \underline{75.12} \\
\rowcolor{gray!20}\textbf{\ourmethod} & \textbf{90.41} & \textbf{86.67} & \underline{83.03} & \textbf{87.63} \\
\bottomrule
\end{tabular}}
\end{minipage}
\end{table}

% \vspace{-.5cm}
\section{Additional Method Details}
\label{sec:supp_method}

\subsection{Prompts}

In Stage~1 (Motion-Language Alignment Stage), we use the following prompt, where \textcolor{green!80!black}{\texttt{<motion>}} indicates the insertion point of the motion sequence tokens.

\begin{tcolorbox}[breakable, enhanced jigsaw, title=Stage~1 (Motion-Language Alignment) Prompt]
\textcolor{green!80!black}{\texttt{<motion>}} Given a human motion sequence, describe the motion with natural language according to the movement of human.
\end{tcolorbox}
\begin{tcolorbox}[breakable, enhanced jigsaw, title=Stage~2 (Motion-Pair Finetuning) Prompt]
\textcolor{red}{\texttt{<motion\_s>}} \textcolor{green!80!black}{\texttt{<motion\_t>}}

You are an expert in motion understanding and motion differences analysis. I will provide you with two motion sequences, the first performs some actions, and the second presents the standard actions. In order to achieve the standard actions, you should provide a detailed, clear instruction on what the first person should do in a one-sentence format. The descriptions could include the changes in body parts, positions, motion patterns, overall movements, or other relevant aspects. In this action, you should mainly consider the changes of \textcolor{blue}{\{body parts\}}.

Here are some examples: 'do it in a smaller circle', 'slower and in a smaller circle'.

\end{tcolorbox}

\begin{figure*}[]
    \centering
        \begin{subfigure}{0.32\linewidth}
        \centering
        \includegraphics[width=\linewidth]{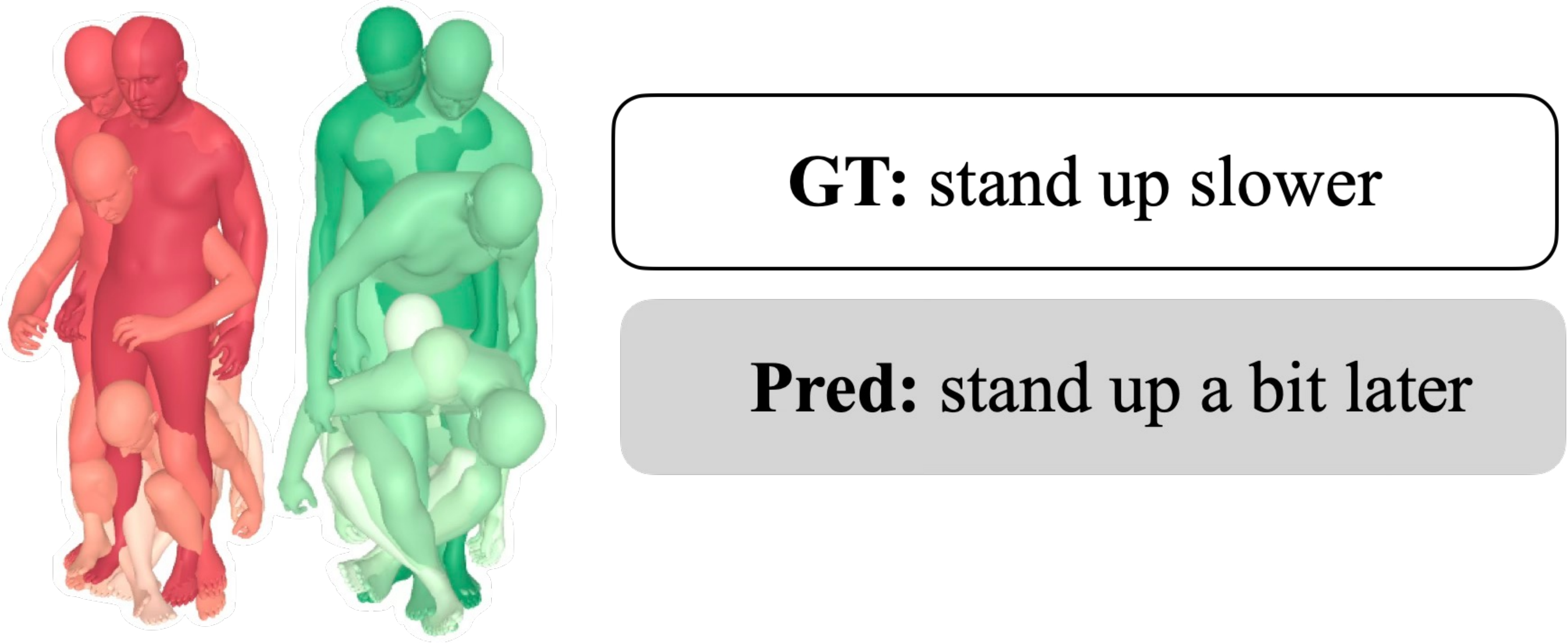}
        \caption{semantically close but still inaccurate.}
        \label{fig:supp_fail1}
        \end{subfigure}
    \hfill
        \begin{subfigure}{0.32\linewidth}
        \centering
        \includegraphics[width=\linewidth]{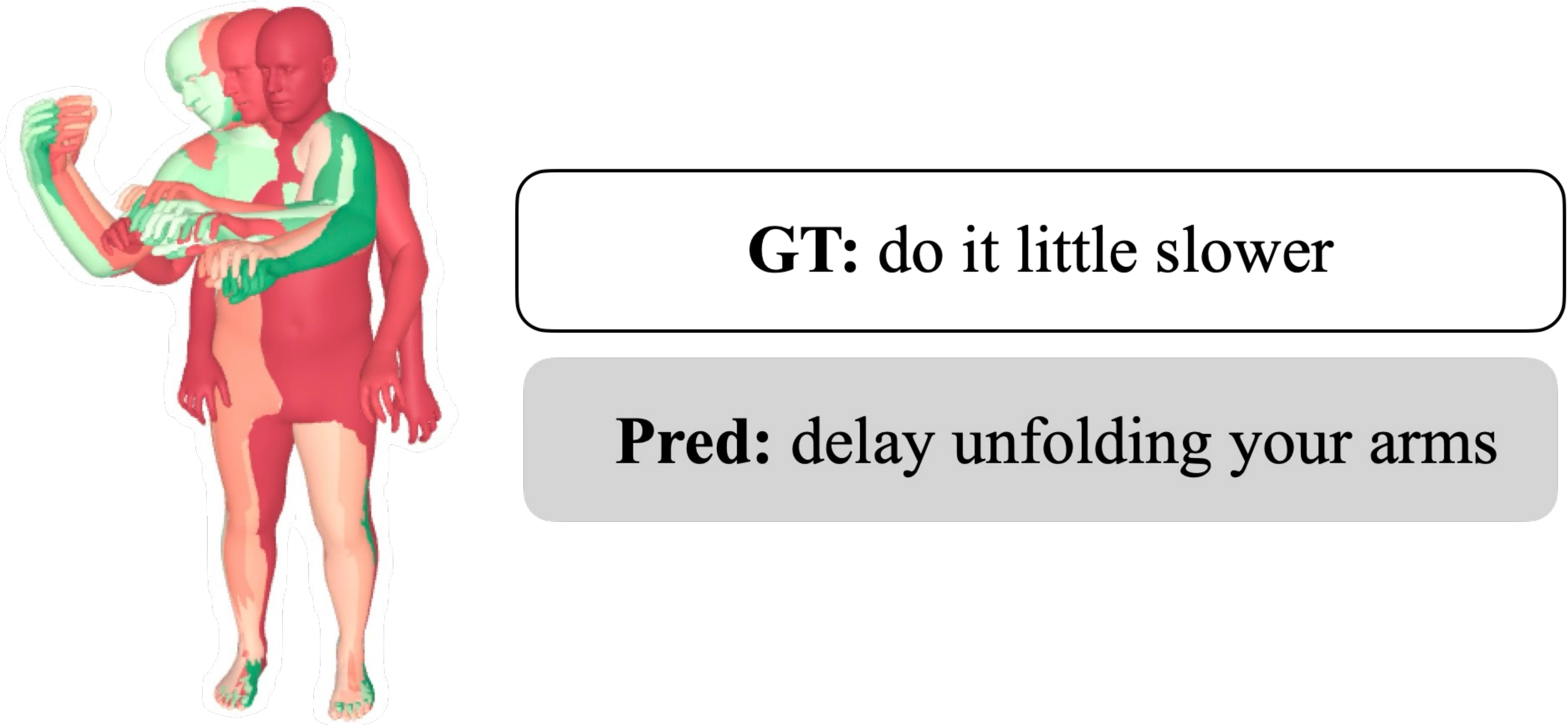}\caption{overfocus on localized body part changes over global trends.}
        \label{fig:supp_fail2}
        \end{subfigure}
    \hfill
        \begin{subfigure}{0.32\linewidth}
        \centering
        \includegraphics[width=\linewidth]{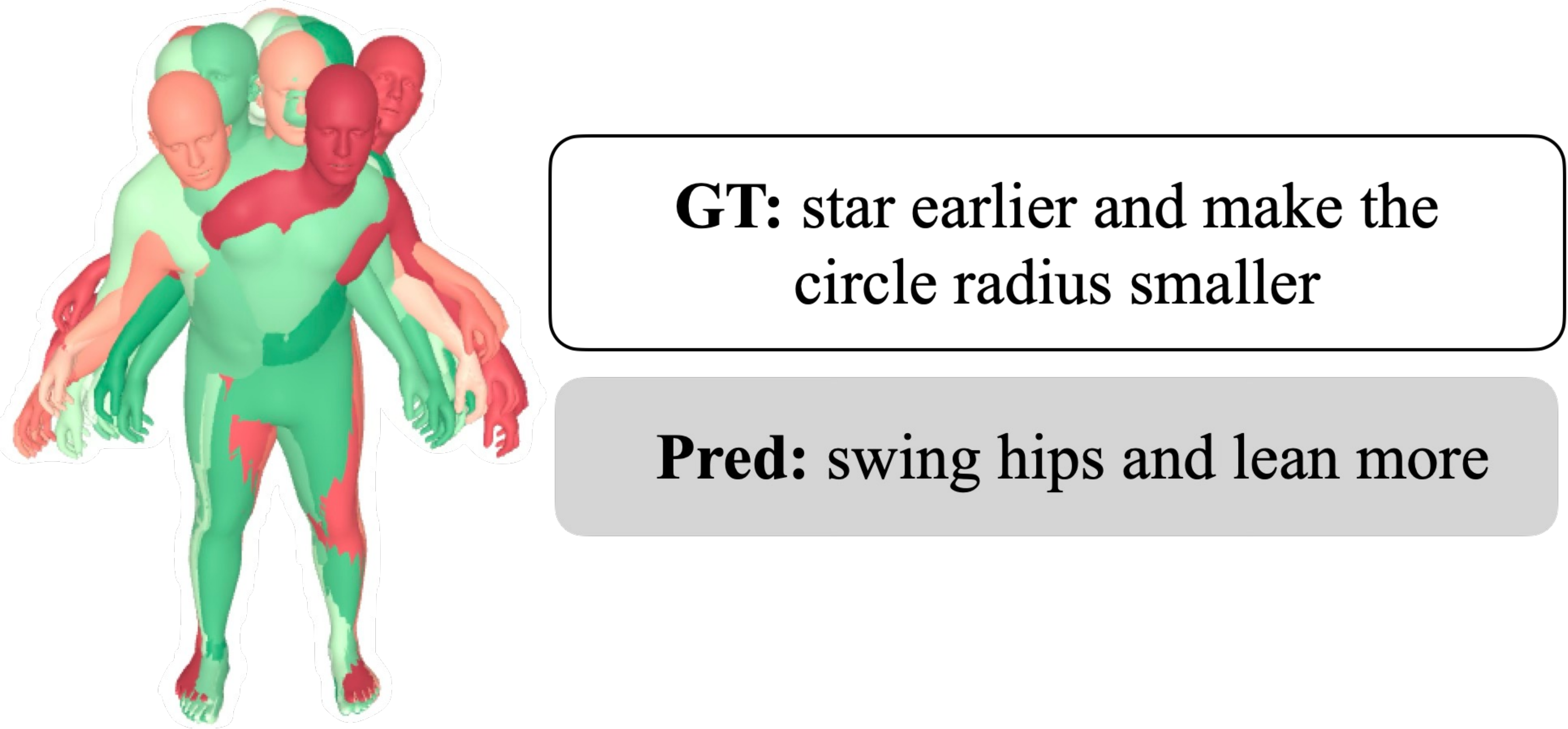}
        \caption{compositional edits involve body part changes and overall trend.}
        \label{fig:supp_fail3}
        \end{subfigure}
    \caption{Some failure cases on MotionFix.}
    \label{fig:supp_failure}
\end{figure*}

In Stage~2 (Motion-Pair Finetuning Stage), we use the above prompt, where \textcolor{red}{\texttt{<motion\_s>}} and \textcolor{green!80!black}{\texttt{<motion\_t>}} indicate the source and target motion.

\subsection{Dataset Construction Details}
\label{sec:supp_data}

\begin{figure*}[]
    \centering
    \includegraphics[width=\linewidth]{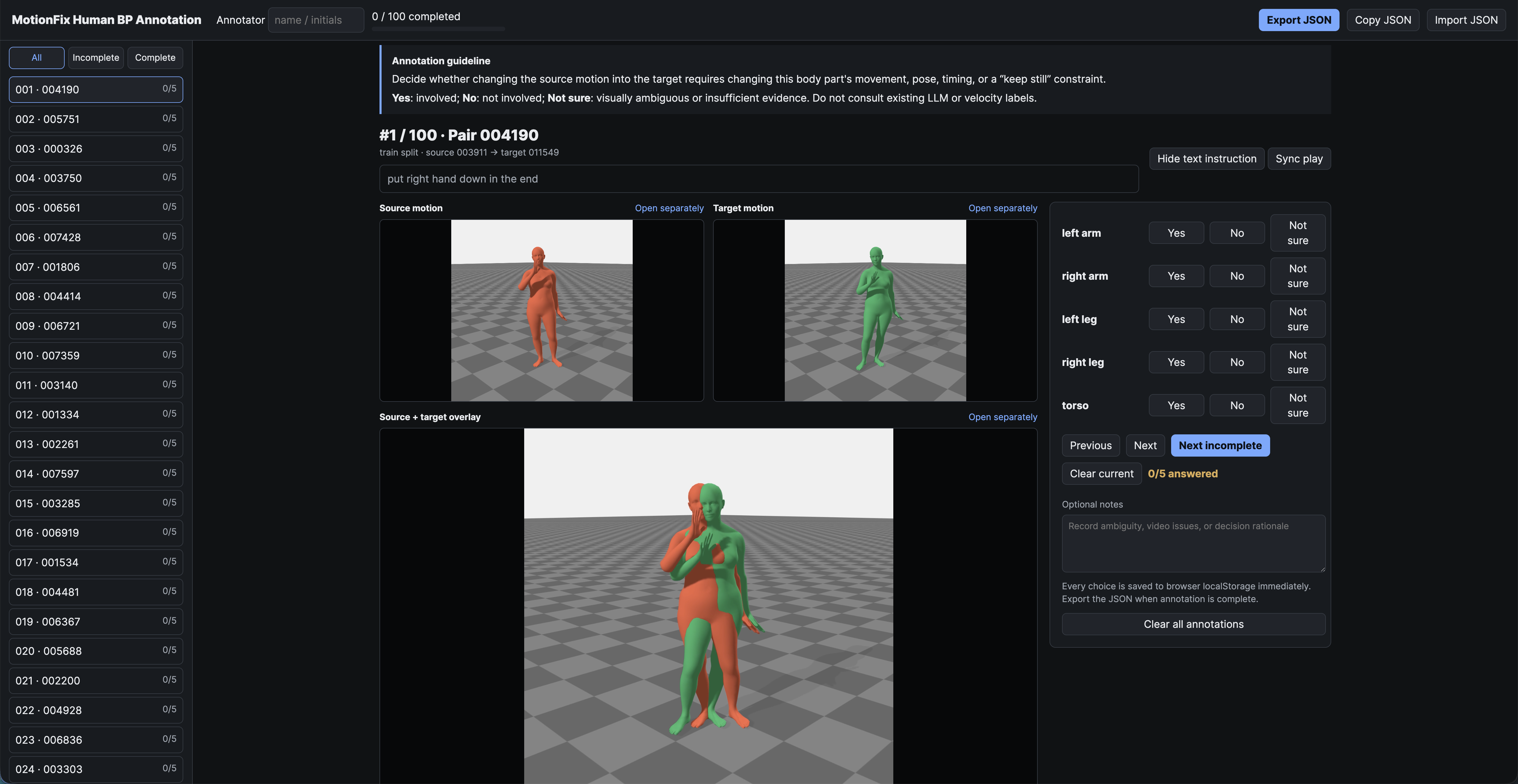}
    \caption{\textbf{Human annotation interface.} For each motion pair, the annotator inspects the source, target, their synchronized overlay, and the instruction, and labels each body part as \emph{yes}, \emph{no}, \emph{not sure}, during the source-to-target transformation.}
    \label{fig:supp_bp_annotation}
\end{figure*}

As a supplement to the data construction in Sec.3.2, we show the details and analysis of our LLM-annotated body parts.
We randomly sample 100 source-target motion pairs for manual verification. As illustrated in~\cref{fig:supp_bp_annotation}, the annotator inspects source, target, their synchronized overlapped pair, and the instructions, and select \emph{yes}, \emph{no}, or \emph{not sure} to each of the five body parts. 
To access the reliability of synthesized labels, we compute the accuracy of each body part as the binary agreement with human annotations, excluding the ambiguous (\emph{not sure}) cases, and report the marco-average across body parts. As a comparison, we construct a kinematic baseline by thresholding the source-target velocity difference of each body parts to obtain the binary involved labels. Here the threshold is set to 0.3. 
As is shown in~\cref{tab:gpt_bp_eval}, LLM-annotated labels achieve 82.65\% agreement with the human annotations compared with 81.56\% velocity baseline, which shows the generally consistent with human judgments.

\section{Analysis of Failure Cases}
\label{sec:supp_failure}

We further analyze the representative failure cases of our \ourmethod in~\cref{fig:supp_failure}. We observe three common error patterns. First, for the general motion changes in the transition edits, the model may generate descriptions that are semantically close yet still inaccurate. For example, as shown in~\cref{fig:supp_fail1}, \textit{stand up slower} may be predicted as \textit{stand up a bit later}, which are similar in wording, but correspond to different changes. This suggests that the model does not always clearly separate the temporal offset from motion speed. Second, for transition edits that describe an overall temporal or dynamic trend, the model sometimes overfocuses on localized body part changes over global trends. As shown in~\cref{fig:supp_fail2}, edits such as \textit{do it little slower} may be incorrectly predicted as \textit{delay unfolding your arms}.
Third, for the whole body changes, the model struggles with compositional edits simultaneously involving body part changes and an overall motion trend. In such cases, the generated captions often capture only part of the changes while missing other aspects. As shown in~\cref{fig:supp_fail3}, the edits \textit{start earlier and make the circle radius smaller} is reduced to \textit{swing hips and lean more}, which misses both temporal information and the global position constraint.

Overall, these failure cases indicate that, although our model improves body part grounding and source-target difference understanding, modeling complex and compositional edits remains challenging.

\end{document}